\documentclass[letterpaper,10pt,conference]{IEEEtran}
\usepackage{graphicx,amsmath,amssymb,booktabs,array,xcolor,cite,url}
\usepackage[hidelinks]{hyperref}
\graphicspath{{figures/}}
\begin{document}
\title{Predicting and Ranking Participant Ratings in Physical Human--Robot Interaction}
\author{\IEEEauthorblockN{Jaeseok Kim$^{1*}$, Seif Farag$^2$, Anand Kumar Mishra$^3$, Filippo Cavallo$^1$, and Jee-Hwan Ryu$^2$}
\IEEEauthorblockA{\small $^1$Department of Industrial Engineering, University of Florence, Florence, Italy\\
$^2$Department of Civil and Environmental Engineering, KAIST, Daejeon, South Korea\\
$^3$Department of Mechanical, Materials and Aerospace Engineering, West Virginia University, Morgantown, WV, USA\\
$^*$Corresponding author: \texttt{jaeseok.kim@unifi.it}}}
\maketitle
\begin{abstract}
Can robot logs help identify interactions that participants rated less favorably? We retrospectively analyzed 800 trials from 20 participants, each of whom completed ten repetitions of four teleoperated physical human--robot interaction tasks. We ranked trials within each participant and task, defining the target as ratings outside the two most favorable archived categories. An exploratory leave-one-participant-out analysis compared a logistic baseline using task identity, trial identifier and recorded length with a model that also used nine summaries of robot motion and wrist force and torque. Adding these summaries changed within-group AUROC by $+0.002$ (95\% participant-bootstrap interval $-0.037$ to $+0.039$). In a simulated selection of three of ten trials, the expected number of less favorably rated trials was 1.38 for random selection, 1.81 for the baseline and 1.78 for the augmented model. The baseline improved on random selection by 0.43 trials per group (95\% interval $+0.29$ to $+0.58$). In a separate exploratory analysis, sensor-conditioned text agreed with binary rating labels in 55.75\% of trials, compared with 58.38\% for a fixed verbalization of classifier predictions. In this dataset, trial identifiers and recorded length provided a useful benchmark for ranking repeated interactions. The nine robot summaries showed no clear additional benefit over that benchmark.
\end{abstract}
\section{Introduction}\label{sec:introduction}

When a service robot hands over an object or makes direct contact, completing the task tells us little about how the person experienced the exchange. Research on physical human--robot interaction (pHRI) has measured release timing, interaction force, compliance and synchrony, among other properties of contact~\cite{Haddadin2016,Ortenzi2021,Prasad2022,Penzotti2025,Leusmann2025,Saood2026}. Studies of robot-led physical guidance and human--robot fluency likewise distinguish measured behavior from the judgments people report afterward~\cite{Charbonneau2026,Hoffman2019}.

Sensing studies have used targets such as preferred grasps, handover failure and task-specific quality scores~\cite{Bestick2018,Thoduka2024,Jiang2026}. Other multimodal HRI studies pair recordings with questionnaires or associate trust labels with experimental conditions~\cite{Gucsi2025,Campagna2026}. We study an overall rating for one completed interaction. Collecting these ratings for every encounter may be impractical in repeated evaluations. We therefore assess whether the log can help a reviewer choose which recordings to inspect when ratings are unavailable. In our study, the collected ratings provide the outcomes for testing that use case.

Task identity can predict ratings if tasks differ in how often participants give favorable responses, but it assigns the same score to all repetitions of a task for a given participant. A comparison for retrospective ranking can also use the trial identifier and the length of the completed recording. This leads to our main question. How much ranking and review yield do summaries of robot motion and wrist wrench add beyond that baseline when the target participant was held out of model fitting?

Robot-generated accounts and multimodal language conditioning also motivate the use of short sentences alongside trial records~\cite{Barmann2021,WangRonAr2025,WangCoRI2025,Lian2025}. Once a trial is selected, a generated report can express an appraisal and describe something that happened physically. We compare its expressed appraisal with the participant-derived rating label and evaluate rough-motion wording against measured changes in robot velocity.

The study contributes three empirical comparisons.
\begin{enumerate}
\item In four teleoperated tasks, a review baseline using the trial identifier and recorded length as well as task identity ranked repeats within participant and task. Selecting three of ten repeats with this baseline found an additional 0.43 trials with less favorable ratings per group compared with random selection.
\item Nine robot motion and wrench summaries also prioritized less favorably rated encounters. Adding them to that baseline changed within-group area under the receiver operating characteristic curve (AUROC) by $+0.002$ in leave-one-participant-out (LOPO) evaluation, with uncertainty around the change in both ranking and three-trial review yield.
\item Generated text showed limited agreement with the rating labels relative to a fixed classifier verbalization, and flagged rough-motion wording had mean measured velocity-change ranks near the stratum midpoint. This illustrates the need to verify rating agreement and physical descriptions separately in a retrospective reporting workflow.
\end{enumerate}

\section{Materials and methods}\label{sec:methods}

\subsection{Physical interaction dataset}\label{sec:setup}

\begin{table*}[t]
\centering
\caption{Selected interaction datasets and the measurements available for each task. Only measured variables and participant reports are listed.}
\label{tab:datasets}
\footnotesize
\begin{tabular*}{\textwidth}{@{\extracolsep{\fill}}llll@{}}
\toprule
\textbf{Dataset} & \textbf{Interaction} & \textbf{Selected measurements} & \textbf{Participants} \\
\midrule
Stephan et al.~\cite{stephan2023oho} & Human--robot handover & RGB-D, thermal images, point clouds, object pose & 7\\
Carf\'i et al.~\cite{carfi2019multi} & Human--human handover & Motion capture, RGB-D, skeleton, wrist IMU & 18\\
Newman et al.~\cite{newman2022harmonic} & Assisted eating & Gaze, video, EMG, joystick input, robot states & 24\\
Thoduka et al.~\cite{Thoduka2024} & Human--robot handover & RGB, force and torque, robot joint states & 17\\
Kshirsagar et al.~\cite{kshirsagar2023dataset} & Human--human handover & Motion capture, object pose, RGB-D & 24\\
Khanna et al.~\cite{khanna2023multimodal} & Human--human baton handover & Grip force, interaction wrench, motion capture & 26\\
\midrule
\textbf{This study} & Handshake, handovers, fingertip contact & RGB-D, pose, robot logs, participant rating & 20\\
\bottomrule
\end{tabular*}
\end{table*}

Table~\ref{tab:datasets} places the four contact tasks in the context of earlier handover and assistance datasets. Here each retained interaction is paired with one overall rating.
\subsubsection{Apparatus and contact tasks}

\begin{figure}[t]
\centering
\includegraphics[width=.84\columnwidth]{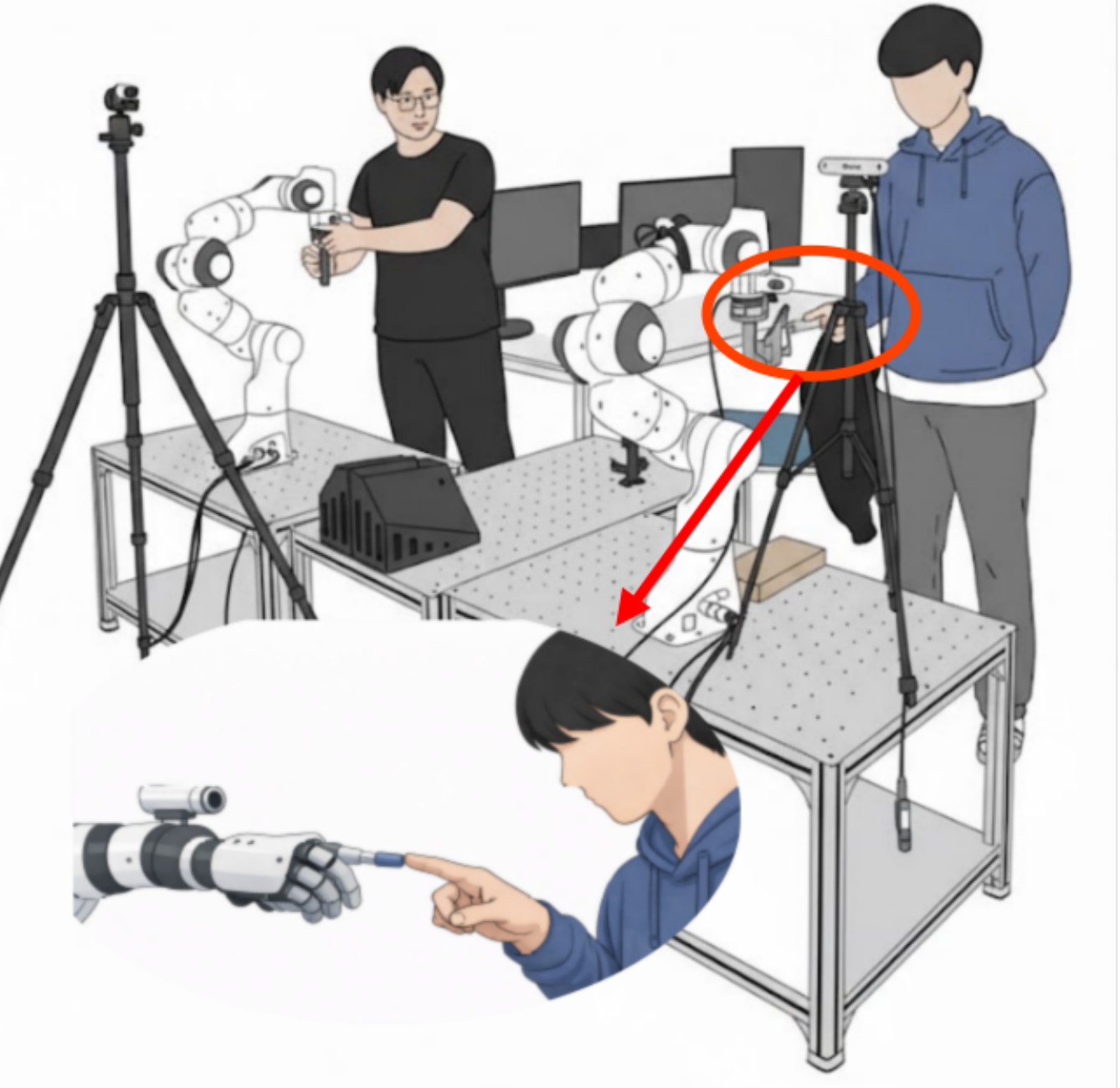}
\caption{Bilateral teleoperation setup with two RGB-D cameras. The experimenter (left) operated the leader arm while the participant (right) interacted with the follower arm. The inset shows contact between the participant's fingertip and the robot's fingertip.}
\label{fig:setup}
\end{figure}

To collect the dataset, we used a bilateral teleoperation setup in which an experimenter controlled a leader arm and a follower arm physically interacted with the participant. Two RGB-D cameras recorded the interaction from different viewpoints (Fig.~\ref{fig:setup}). We selected four repeatable tasks to cover three forms of physical contact with the same apparatus. The handshake provided sustained direct contact between the participant's hand and the robot \cite{Prasad2022}. The human-to-robot and robot-to-human handovers provided object-mediated contact with opposite giver and receiver roles \cite{Ortenzi2021}. Fingertip-to-fingertip contact provided a brief direct contact at a localized point. The inset of Fig.~\ref{fig:setup} shows the participant touching the robot's fingertip.

\subsubsection{Recordings and trial retention}

Twenty adults aged 24--40 years participated (16 men and four women). Each participant completed ten retained trials in each of the four tasks, yielding 200 trials per task and 800 in total. A trial was repeated if a recording stream was missing or if the interaction was performed incorrectly. The same retention procedure was applied across participants.

We recorded color and depth from both cameras, the follower arm's motion and wrist wrench, and the participant's skeletal pose. The follower-arm record comprised end-effector Cartesian position and orientation, linear and angular velocity, joint positions, velocities and torques, and three-axis wrist force and torque. Skeletal keypoints provided an additional record of participant movement and were included in the interaction time series alongside the robot channels. The streams were aligned on a common 3~Hz timeline. This rate accommodated the computational cost of producing aligned depth frames. The retained robot and pose streams shared 21{,}493 aligned frames. The follower-arm logs before robot--pose trimming contained 14 to 64 frames per trial (mean 26.9, SD 6.0).

All participants provided informed consent. Recordings were handled under institutional data-governance guidelines. Raw RGB-D recordings may contain identifiable images, so access to them is subject to participant consent and institutional policy. Derived measurements such as pose, robot state, and force and torque can be de-identified before sharing.

\subsubsection{Post-trial ratings and derived labels}\label{sec:ratings}

Before data collection, we asked participants to consider naturalness, practicality, comfort, safety, speed, and timing when evaluating each interaction. After each trial, participants gave one overall rating on a six-point scale (1--6) without a neutral option. Hauser et al.~\cite{Hauser2023} also used a six-point format without a neutral midpoint to assess perceptions following human--robot encounters.

The archived rating files store six ordered codes, $r_i\in\{0,1,2,3,4,5\}$. We verified code and label agreement by matching the ordinal ratings, the three-class labels, and the binary prediction export by trial identifier. The three-class analysis grouped codes 0--1 as positive (432 trials), code 2 as neutral (176), and codes 3--5 as negative (192). In all 800 matched trials, the binary label preserved the positive group ($y_i=1$) and combined the neutral and negative groups as non-positive ($y_i=0$, 368 trials). Neutral here denotes an analysis category. The retained files verify the mapping from archived codes to analysis classes. They do not contain the participant-facing question, the endpoint wording, or a record linking each displayed response number to its archived code.

Grouping ordinal ratings to study the direction of perceived robot performance has precedent in robot navigation. Zhang et al.~\cite{Zhang2025} contrasted low ratings with medium-to-high ratings on a five-point scale. Here we used the archived grouping to reproduce the original binary comparisons and tested the effect of moving the neutral group to the positive side (codes 0--2 versus 3--5) in the retrospective logistic analysis. Table~\ref{tab:data} summarizes the dataset.

\begin{table}[t]
\caption{Participant responses and synchronized recordings.}\label{tab:data}
\centering\footnotesize
\begin{tabular}{@{}p{0.32\columnwidth}p{0.62\columnwidth}@{}}
\toprule
Attribute & Value \\
\midrule
Participants & 20 adults aged 24--40 years (16 men, four women) \\
Physical tasks & Handshake, handover in each direction, and fingertip-to-fingertip contact \\
Trials & 800 total, 200 per task and 10 per participant per task \\
Recorded signals & Two RGB-D viewpoints, pose keypoints, follower-arm state and wrist force/torque \\
Aligned robot--pose pairs & 21{,}493 at 3~Hz \\
Retained follower-arm frames & 21{,}498 at 3~Hz, 14--64 per trial \\
Post-trial response & One overall rating on a six-point scale \\
Binary rating label & Archive codes 0--1: positive (432 trials), 2--5: non-positive (368 trials) \\
Language target & Synthetic training text generated from the task context and derived label \\
\bottomrule
\end{tabular}
\end{table}

\subsubsection{Synthetic text targets}

\begin{figure}[t]
\centering
\includegraphics[width=\columnwidth]{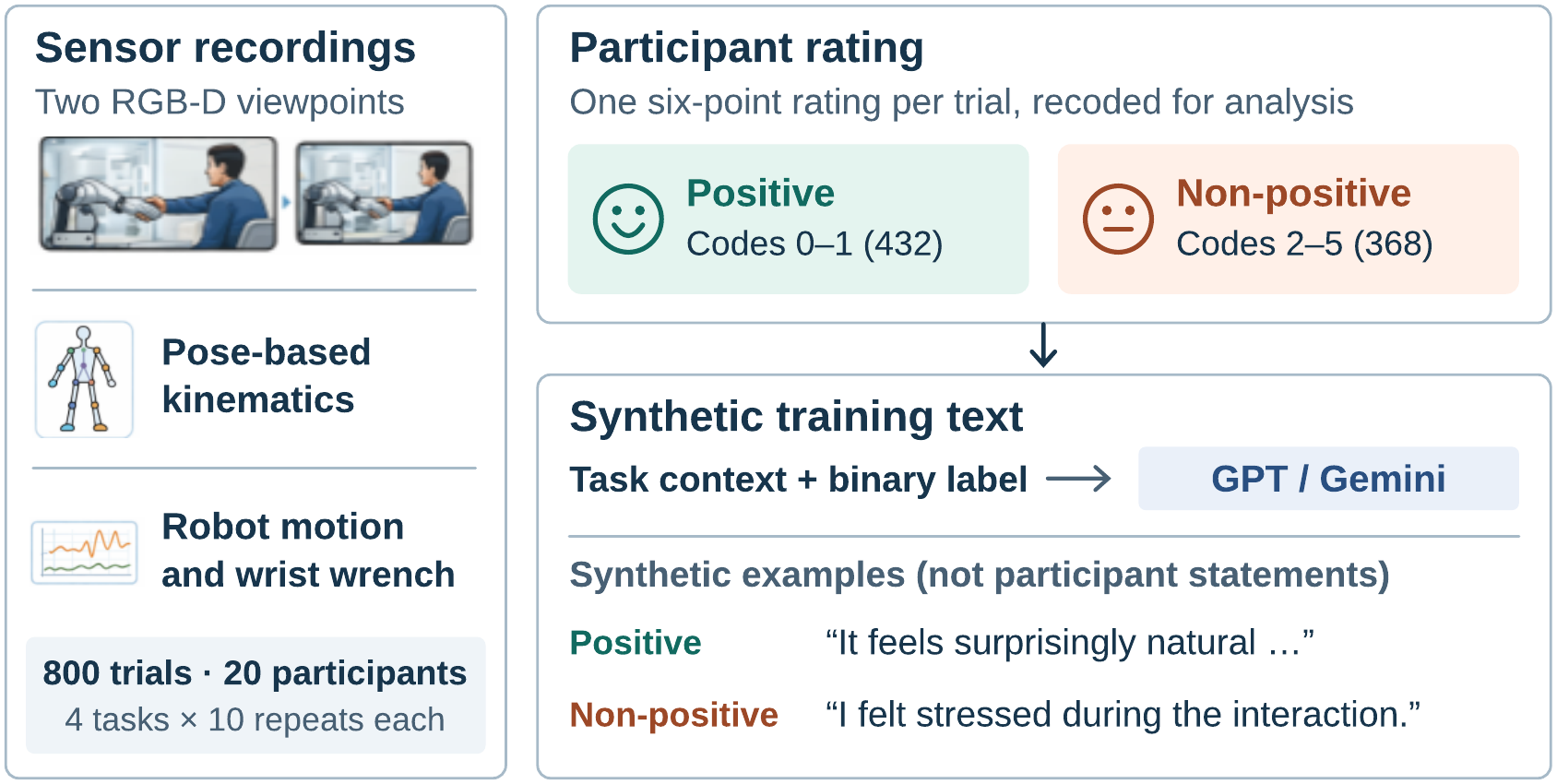}
\caption{Trial recordings, participant ratings and synthetic training texts. Each physical trial produced sensor recordings and one post-trial rating. The binary label was derived from the stored rating code. GPT and Gemini generated training texts from the task context and the binary label.}
\label{fig:dataset}
\end{figure}

For the language experiment, GPT and Gemini generated trial-associated texts from the experimental task context and the derived binary label (Fig.~\ref{fig:dataset}). The task context and label specified the requested evaluative direction. The generators received no trial-level sensor measurements, so any motion or contact details in the training targets were unverified. Participants provided the overall rating. The text was stored by trial identifier and used as a training target for the projector and language model described below.

\begin{figure*}[t]
\centering
\includegraphics[width=.94\textwidth]{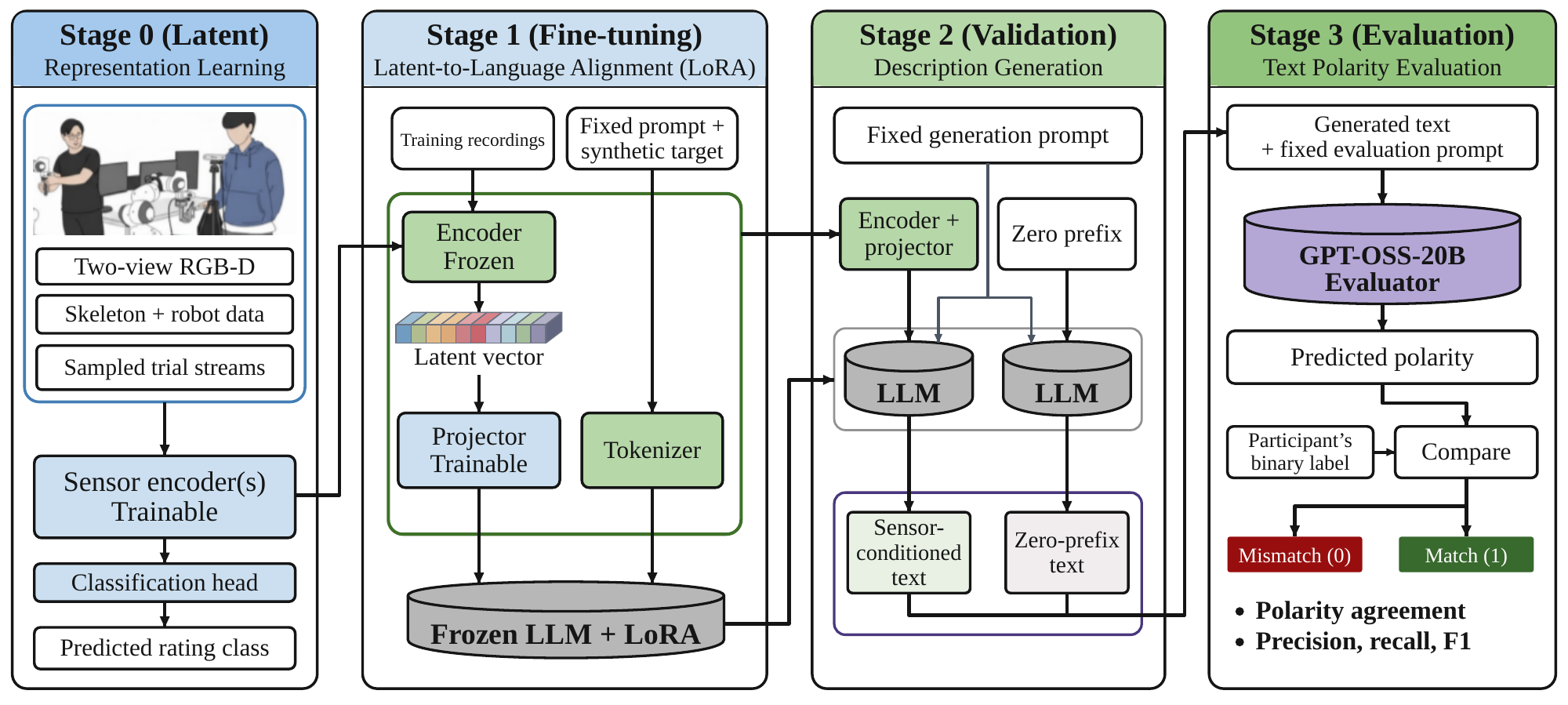}
\caption{Neural classification and language analysis. Stage 0 predicts the rating class. Stage 1 aligns the frozen encoder with a language model. Stages 2 and 3 generate text and evaluate its polarity. The participant rating enters the final comparison separately. The logistic ranking analysis uses the recorded trial features directly.}
\label{fig:stages}
\end{figure*}
\subsection{Participant-held-out analysis of review priorities}\label{sec:direct-baselines}

\subsubsection{Inputs and splits}
We first compared a training-majority rule, a task-only logistic model and a logistic model adding nine robot summaries to task identity at a fixed threshold. We then examined ranking within participant and task. After inspecting those results, we added the trial identifier and recorded-length comparisons, the review-budget analysis, and the duration sensitivity checks. These retrospective analyses used the same 800 trials. The original grouping distinguishes the two most favorable archived codes (0--1) from the four remaining codes (2--5), including the code called neutral in the archived three-class analysis. We refer to the latter group as \emph{less favorably rated trials}.

The numeric identifier suffix was 0--9 within each participant--task group. We could not verify the actual execution sequence or how replacement attempts were numbered. Recorded length was the number of retained follower-arm frames at 3~Hz, before trimming to frames shared with pose. Across all trials, there were 21,498 follower-arm frames and 21,493 robot--pose frame pairs (Table~\ref{tab:data}). The nine summaries were cumulative end-effector path length and the median and 90th percentile of each of four magnitudes (linear velocity, angular velocity, wrist force and wrist torque). We evaluated task identity with the identifier suffix, recorded length, both, the nine summaries, or all of these inputs. We call the model with task, identifier and length the \emph{review baseline}, and the model with task plus the nine summaries the \emph{robot-summary model}.

We used the original five participant-grouped splits (16 participants for fitting and four held out per split) and a separate leave-one-participant-out (LOPO) evaluation (19 for fitting, one held out). Each logistic model used one-hot task indicators and a fixed $L_2$ penalty ($C=1$). The numeric predictors were standardized using training participants only. All models in a comparison used identical splits.

\subsubsection{Ranking, review budget and uncertainty}
We computed the area under the receiver operating characteristic curve (AUROC) for each participant--task group containing both rating classes. AUROC gives tied scores half credit. We averaged across eligible tasks for each participant and then weighted participants equally. We also report the AUROC pooled over all 800 held-out scores and accuracy at a positive-class probability threshold of 0.5.

We simulated trial selection using recorded ratings as the evaluation criterion. No human reviewer inspected the selected trials as part of this evaluation. For a budget of $k=1$ to $5$ recordings out of ten repeats, we selected trials in order of increasing positive-class probability and counted how many were less favorably rated. The count was averaged across all 80 groups, including groups with a single rating class. We used the exact expected count under uniform tie-breaking at the selection boundary. The uniform-random comparator has expected count $k$ times the fraction of less favorably rated trials within each group. We report 95\% paired percentile intervals for AUROC contrasts and the three-trial budget using 50,000 resamples of the 20 participant blocks (seed~42), conditional on the fitted held-out scores.

\subsubsection{Sensitivity analyses}
We repeated LOPO with a midpoint division (codes 0--2 versus 3--5) and assessed the association of recorded length and the identifier with the original six ordered codes. We computed Spearman correlations within groups where both variables varied, averaged across groups within each participant, and then across participants. We also checked a quadratic identifier term. To examine the contribution of variation in robot summaries associated with frame count, we regressed each summary on frame count within task using training data only. We generated residuals for training and held-out observations from that fit and evaluated the residual summaries using the same logistic protocol.

In a separate time-resolved LOPO comparison, we averaged 39 robot channels and, separately, 66 pose channels over four consecutive bins of the shared frame sequence. Five trials had one extra robot frame and 13 had one extra pose frame. The 18 unpaired terminal frames were dropped in this comparison. We concatenated the bin averages in order. With a stronger fixed penalty ($C=0.01$) for this higher-dimensional comparison and training-only scaling in all its models, we also checked whether explicitly supplying recorded length changed the ranking of the robot-bin model.

We also checked a model specification in which each numeric predictor was centered within each complete participant--task group, using only predictor values from the ten completed recordings in that group. The same transformation was applied independently to groups in training and held-out data, without using ratings for centering. Standardization and model fitting still used training participants only. This check assumes the full group is available at review time.

\subsection{Secondary analysis of generated reports}\label{sec:neural-validation}

Fig.~\ref{fig:stages} outlines the secondary analysis. We analyzed existing outputs for all 800 trials to test agreement with participant-derived labels and the grounding of rough-motion descriptions. This analysis did not apply the review ranking or restrict generation to the recordings selected by it. A ResNet-18 and Transformer fusion classifier encoded RGB-D and interaction time series~\cite{He2016,Vaswani2017}. Its frozen trial representation conditioned Qwen3-4B~\cite{Qwen2025} through a learned prefix. We compared one sensor-conditioned continuation per trial with a zero-prefix continuation and with a fixed verbalization of the classifier label. GPT-OSS-20B~\cite{OpenAI2025} assigned text polarity without access to the trial recordings; the judge was not checked against human annotations. Agreement counted unusable text outputs as failures. Stage~0 and Stage~1 checkpoints were chosen from the validation splits, and Stage~0 time-series normalization included validation observations. These outputs provide a diagnostic comparison, independent of the retrospective logistic analysis. The reference configuration used 16 samples per stream, eight continuous prefix positions and rank-eight LoRA. The projector and adapters were trained on synthetic targets with prompt, prefix and padding tokens masked in the loss. Generation used up to 64 new tokens, temperature 0.7, top-$p$ of 0.9 and repetition penalty 1.05.

The rough-motion audit compared sensor text with a separate predicted-label language control using the same generator. We ranked the 90th percentile of consecutive logged linear-velocity changes within strata defined by task, participant-derived label and classifier label. We compared the motion ranks of trials whose outputs used predefined rough-motion terms. The lexical rule linked robot movement or motion to \emph{jerky, jarring, abrupt, erratic, choppy}, or \emph{uneven} using a copula or perception verb and optional intensifier. Intervals used 50{,}000 paired participant-block resamples (seed 42), holding strata and ranks fixed. Angular velocity and speed-normalized linear changes were additional checks.

\begin{center}
\setlength{\fboxsep}{5pt}
\fcolorbox{black!45}{black!4}{\parbox{.92\columnwidth}{\footnotesize
\textbf{Stage 2. Generation prompt (user instruction)}\\
Describe the human's experience during the interaction in one natural English sentence.\par\smallskip
\textbf{Stage 3. Evaluation prompt (excerpt)}\\
You must choose exactly ONE label: Negative or Positive.}}
\end{center}
\subsubsection{AI assistance}

ChatGPT assisted with implementing and checking the retrospective analyses and drafting and restructuring the manuscript revision. Claude provided feedback on draft revisions. The language models used to generate synthetic study targets and score the generated outputs are described above. The authors are responsible for checking the reported analysis and interpretations.

\section{Results}\label{sec:results}

\subsection{Ranking repeated interactions}\label{sec:direct-results}

Of the 800 ratings, 432 fell in the two most favorable categories and 368 fell outside them. The positive-class proportion ranged from 42.50\% to 65.50\% by task and from 30.00\% to 82.50\% by participant. Seventy-three of the 80 participant--task groups contained both classes, covering all 20 participants. Task-only gave a within-group AUROC of 0.500 because its scores tied all repeats.

\begin{table}[!t]
\centering
\caption{Ranking performance on identical participant-held-out splits. The within-group analysis averages the AUROC over mixed-class groups within each participant and then over participants. Pooled LOPO (leave-one-participant-out) uses all 800 held-out predictions.}
\label{tab:review-ranking}
\footnotesize
\setlength{\tabcolsep}{3pt}
\begin{tabular}{@{}p{.43\columnwidth}rrr@{}}
\toprule
& \multicolumn{2}{c}{Within group} & Pooled \\
\cmidrule(lr){2-3}
Inputs & 5-fold & LOPO & LOPO \\
\midrule
Task only & 0.500 & 0.500 & 0.482 \\
Task + identifier & 0.640 & 0.640 & 0.596 \\
Task + recorded length & 0.688 & 0.688 & 0.626 \\
Review baseline\newline (task + ID + length) & 0.697 & 0.697 & 0.651 \\
Task + 9 robot summaries & 0.648 & 0.647 & 0.606 \\
Baseline + 9 robot summaries & 0.706 & 0.698 & 0.656 \\
\bottomrule
\end{tabular}

\smallskip
\raggedright Contrasts are computed before rounding.
\end{table}

The review baseline and robot-summary model achieved within-group AUROCs of 0.697 and 0.647 in LOPO, respectively (Table~\ref{tab:review-ranking}). The paired difference was $+0.049$ (95\% participant-bootstrap interval $-0.030$ to $+0.127$). Adding the summaries to the baseline yielded a change of $+0.002$ ($-0.037$ to $+0.039$). In the original five folds, it was $+0.008$ ($-0.031$ to $+0.048$). Under the midpoint grouping, 62 groups remained eligible, including groups from all 20 participants. Adding the summaries to the baseline changed LOPO AUROC from 0.694 to 0.713 (paired change $+0.019$, $-0.018$ to $+0.058$).

Although task-only ties all repeats within each group, its pooled LOPO AUROC was 0.482. For a given task, leaving out participants with higher favorable-rating rates reduced the training prevalence and typically lowered their predicted scores. Across the 20 LOPO fits, the task-specific score correlated positively with training prevalence (Spearman $\rho$ from 0.982 to 0.989 across tasks) and negatively with held-out prevalence (from $-0.989$ to $-0.982$). Pooling predictions from different fits introduces this comparison across participants. The study's ranking outcome compares repeats from the same fitted model.

\begin{figure}[t]
\centering
\includegraphics[width=\columnwidth]{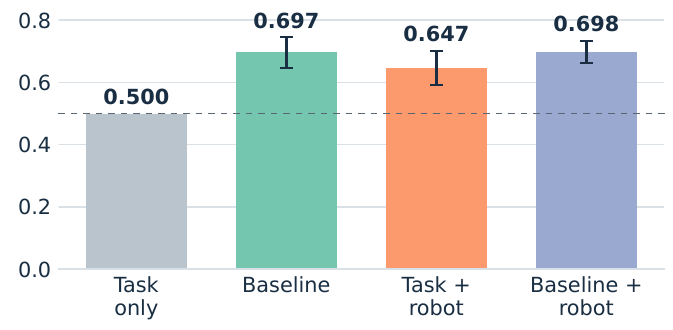}
\caption{Within-group AUROC under leave-one-participant-out evaluation. Baseline uses task, trial identifier and recorded length; robot denotes nine motion and wrist-wrench summaries. Error bars show 95\% participant-bootstrap intervals. The dashed line marks chance-level ranking.}
\label{fig:review-results}
\end{figure}

The within-group centered specification changed the LOPO AUROC increment to $+0.019$ (95\% participant-bootstrap interval $-0.027$ to $+0.066$). At three selected recordings, both the centered baseline and the expanded model found 1.80 less favorably rated trials per group, with paired change $0.000$ ($-0.138$ to $+0.125$). For the uncentered LOPO increment, a participant-level paired $t$ interval was $-0.040$ to $+0.043$. Fig.~\ref{fig:review-results} shows the uncentered within-group AUROC comparison.

\subsection{Yield with a fixed review budget}\label{sec:review-budget}

\begin{table}[!t]
\centering
\caption{Mean count of less favorably rated trials among selected recordings, evaluated over all 80 participant--task groups in LOPO. Each logistic model includes task identity. Random is the expectation under uniform selection within the group.}
\label{tab:review-yield}
\footnotesize
\setlength{\tabcolsep}{3pt}
\begin{tabular}{@{}rrrrr@{}}
\toprule
$k$ & Random & Baseline & \shortstack{Robot\\summaries} & \shortstack{Baseline\\+ summaries} \\
\midrule
1 & 0.460 & 0.713 & 0.638 & 0.713 \\
2 & 0.920 & 1.225 & 1.138 & 1.288 \\
3 & 1.380 & 1.813 & 1.775 & 1.775 \\
4 & 1.840 & 2.263 & 2.263 & 2.313 \\
5 & 2.300 & 2.788 & 2.700 & 2.813 \\
\bottomrule
\end{tabular}

\smallskip
\raggedright Contrasts are computed before rounding.
\end{table}

In the simulated selection of three of ten repeats, random selection found 1.38 less favorably rated trials per group on average (Table~\ref{tab:review-yield}). The baseline improved this by 0.433 trials (95\% interval $+0.294$ to $+0.575$), and the robot-summary model by 0.395 ($+0.264$ to $+0.525$). The baseline minus the robot-summary model was $+0.038$ ($-0.188$ to $+0.250$). Adding the summaries to the baseline changed the count by $-0.038$ ($-0.138$ to $+0.063$). Counts across the other budgets are descriptive. At three trials, task plus length found 1.80 per group and task plus identifier found 1.74. With the midpoint label definition, the count was 0.72 for random selection and 1.03 for the review baseline.

At probability threshold 0.5, LOPO accuracy was 61.25\% for the baseline and 62.13\% with the robot summaries added. The original five-fold comparison increased accuracy from 54.00\% for the training-majority rule to 57.75\% for task identity (paired change $+3.75$ percentage points, 95\% interval $-2.00$ to $+9.50$). Adding robot summaries to task identity reached 58.38\% (paired change $+0.63$ points, $-3.88$ to $+5.00$). This latter change comprised 49 additional correctly classified less favorable ratings and 44 fewer correctly classified favorable ratings.

\subsection{Recorded length and rating direction}\label{sec:length-analysis}

The single-variable models assigned higher favorable-rating scores to shorter recordings and larger identifier suffixes in every split. Each score was monotonic in its predictor within a participant--task group, so its ranking was the same in both splitting designs. For the six ordered archived codes, where larger values indicate less favorable ratings, the participant-averaged Spearman correlations were $+0.31$ (95\% interval $+0.25$ to $+0.37$) for recorded length and $-0.21$ ($-0.27$ to $-0.15$) for identifier. All 80 groups contributed. The direction was consistent across the four task IDs. Adding a quadratic identifier term to the baseline changed LOPO AUROC by $+0.013$ ($-0.005$ to $+0.031$).

The nine participant-averaged within-group Spearman correlations with frame count ranged from $-0.27$ to $+0.32$. Cumulative path length had correlation $+0.32$ (95\% interval $+0.22$ to $+0.41$). With the nine summaries linearly adjusted for length within task, the robot-summary model's AUROC changed from 0.647 to 0.542 (paired difference $-0.106$, interval $-0.148$ to $-0.064$). The residualized model was $+0.042$ above chance ($-0.004$ to $+0.087$). At the three-trial budget, it found 1.45 less favorably rated trials per group, $+0.070$ above random selection ($-0.031$ to $+0.174$). Adding these residual summaries to the baseline changed AUROC by $-0.002$ ($-0.042$ to $+0.034$). In the time-resolved comparison, explicitly supplying frame count to the four-bin robot-channel model raised LOPO AUROC from 0.523 to 0.562 (paired change $+0.039$, $+0.017$ to $+0.062$). With the same penalty, task and frame count alone reached 0.688, task plus pose bins reached 0.585, and task plus both robot and pose bins reached 0.549.

\subsection{Neural prediction and language configurations}
The archived neural models used their checkpoint-selection folds for evaluation. Tables~\ref{tab:direct-config} and~\ref{tab:text-config} separate direct rating prediction from agreement after text generation. The time-series Transformer reached 63.13\% direct accuracy, compared with 58.50\% for the Transformer--ResNet-18 fusion model. The two configurations used different classification heads. RGB-D-only models used different fold assignments. These comparisons describe validation runs and cannot isolate the effect of adding a modality.

\begin{table}[!t]
\centering
\caption{Direct prediction at 16 samples. Accuracy is the mean $\pm$ SD across five validation folds. F1 and average precision (AP) are positive-class fold means (\%).}
\label{tab:direct-config}
\footnotesize
\setlength{\tabcolsep}{2pt}
\begin{tabular*}{\columnwidth}{@{\extracolsep{\fill}}llrrr@{}}
\toprule
Time series & RGB-D & Accuracy & F1 & AP \\
\midrule
\multicolumn{5}{@{}l}{\textbf{Time series only}} \\
Transformer & --- & 63.13 $\pm$ 5.26 & 68.26 & 66.03 \\
GRU & --- & 58.25 $\pm$ 1.99 & 66.85 & 57.31 \\
LSTM & --- & 56.38 $\pm$ 6.27 & 67.48 & 61.33 \\
\multicolumn{5}{@{}l}{\textbf{RGB-D only}} \\
--- & ResNet-18 & 59.13 $\pm$ 1.56 & 70.14 & 62.13 \\
--- & VGG16 & 56.88 $\pm$ 5.35 & 69.70 & 62.30 \\
--- & ViT-B/16 & 54.00 $\pm$ 3.55 & 70.06 & 55.99 \\
\multicolumn{5}{@{}l}{\textbf{Fusion (time series + RGB-D)}} \\
Transformer & ResNet-18 & 58.50 $\pm$ 6.21 & 67.31 & 59.20 \\
Transformer & VGG16 & 55.38 $\pm$ 7.02 & 66.63 & 58.70 \\
Transformer & ViT-B/16 & 61.88 $\pm$ 2.05 & 68.55 & 59.34 \\
GRU & ResNet-18 & 59.50 $\pm$ 4.43 & 67.66 & 59.89 \\
LSTM & ResNet-18 & 54.38 $\pm$ 8.03 & 69.74 & 56.54 \\
\bottomrule
\end{tabular*}
\par\vspace{13pt}
\caption{Qwen3-4B polarity agreement at 16 samples (\%). Sensor and zero denote the two prefixes. BA is balanced accuracy with the sensor prefix. Rank refers to LoRA.}
\label{tab:text-config}
\footnotesize
\setlength{\tabcolsep}{2pt}
\begin{tabular*}{\columnwidth}{@{\extracolsep{\fill}}lrrrr@{}}
\toprule
Encoders & Rank & Sensor & Zero & BA \\
\midrule
\multicolumn{5}{@{}l}{\textbf{Time series only}} \\
Transformer & 8 & 55.38 & 49.38 & 54.19 \\
Transformer & 16 & 54.88 & 47.50 & 54.92 \\
GRU & 16 & 50.63 & 50.88 & 49.33 \\
LSTM & 16 & 50.88 & 47.25 & 50.33 \\
\multicolumn{5}{@{}l}{\textbf{RGB-D only}} \\
ResNet-18 & 8 & 52.75 & 47.63 & 52.47 \\
ResNet-18 & 16 & 53.38 & 51.00 & 52.88 \\
VGG16 & 8 & 54.50 & 49.25 & 52.54 \\
VGG16 & 16 & 50.25 & 49.00 & 49.67 \\
ViT-B/16 & 8 & 52.50 & 51.50 & 51.47 \\
ViT-B/16 & 16 & 50.25 & 52.25 & 50.37 \\
\multicolumn{5}{@{}l}{\textbf{Fusion (time series + RGB-D)}} \\
Transformer + ResNet-18 & 8 & 55.75 & 51.63 & 53.73 \\
Transformer + ResNet-18 & 16 & 53.63 & 51.88 & 52.89 \\
Transformer + VGG16 & 8 & 53.00 & 47.88 & 51.27 \\
Transformer + ViT-B/16 & 8 & 52.75 & 51.25 & 51.54 \\
GRU + ResNet-18 & 8 & 53.13 & 46.25 & 52.39 \\
LSTM + ResNet-18 & 8 & 50.50 & 47.25 & 49.74 \\
\bottomrule
\end{tabular*}
\end{table}

\begin{figure}[!t]
\centering
\includegraphics[width=\columnwidth]{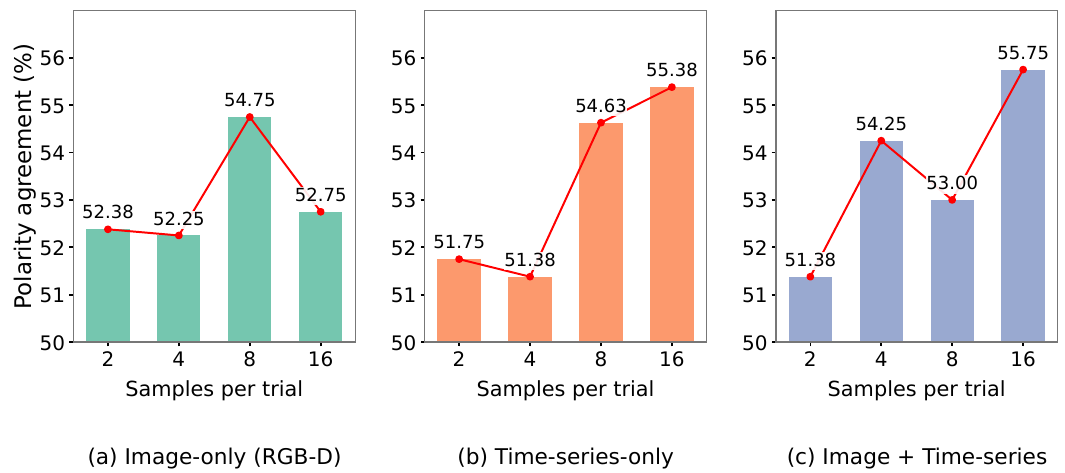}
\caption{Polarity agreement (\%) at four sampling densities. Each value pools 800 validation trials. The vertical axes begin at 50\%.}
\label{fig:sample}
\end{figure}

\begin{figure}[!t]
\centering
\includegraphics[width=\columnwidth]{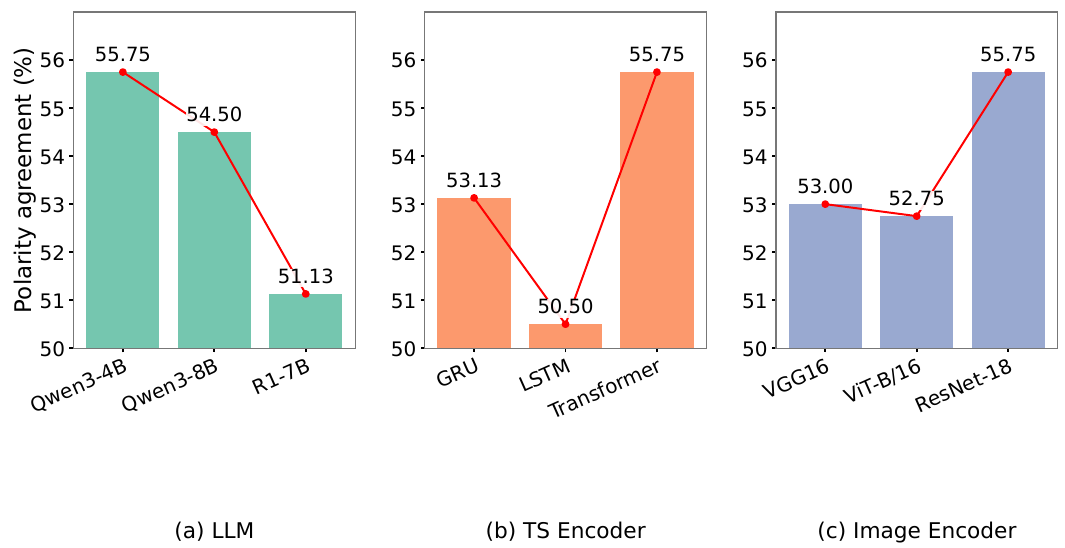}
\caption{Polarity agreement (\%) at 16 samples and rank eight. Each panel varies one component of Qwen3-4B with a Transformer and ResNet-18. R1-7B denotes DeepSeek-R1-Distill-Qwen-7B. Lines connect configurations for visual comparison only.}
\label{fig:config}
\end{figure}

For the reference fusion configuration, increasing the number of samples from two to 16 changed agreement from 51.38\% to 55.75\%, with a decrease between four and eight samples (Fig.~\ref{fig:sample}). At 16 samples, changing the generator or either encoder also changed agreement (Fig.~\ref{fig:config}). Among the four tested LoRA ranks, rank eight gave the highest sensor agreement, whereas rank four gave the largest difference from the zero prefix (Table~\ref{tab:lora-config}). These exploratory comparisons use the polarity scoring rules described in the Methods.

\begin{table}[!t]
\centering
\caption{LoRA rank for Qwen3-4B with Transformer and ResNet-18. Agreement is pooled over 800 trials. The difference is in percentage points.}
\label{tab:lora-config}
\footnotesize
\setlength{\tabcolsep}{2pt}
\begin{tabular*}{\columnwidth}{@{\extracolsep{\fill}}rrrrr@{}}
\toprule
Rank & Added parameters & Sensor (\%) & Zero (\%) & Diff. \\
\midrule
2 & 4{,}128{,}768 & 55.00 & 48.88 & +6.13 \\
4 & 8{,}257{,}536 & 52.00 & 44.00 & +8.00 \\
8 & 16{,}515{,}072 & 55.75 & 51.63 & +4.13 \\
16 & 33{,}030{,}144 & 53.63 & 51.88 & +1.75 \\
\bottomrule
\end{tabular*}
\end{table}

\subsection{Rating polarity in generated text}\label{sec:language-results}
In the Transformer--ResNet-18 reference configuration, sensor-conditioned text agreed with the participant-derived label in 446/800 trials (55.75\%), versus 413/800 (51.63\%) with the zero prefix. The paired difference was $+4.13$ percentage points (95\% participant-bootstrap interval $-0.13$ to $+8.25$). Of the 33 net additional agreements, 32 came from trials with non-positive ratings. Nine sensor-conditioned outputs and eight zero-prefix outputs lacked alphabetic text and counted as failures (Table~\ref{tab:language-results}). Among alphabetic outputs, Cohen's $\kappa$ with the rating-derived label was 0.091 for sensor-conditioned text, $-0.004$ for zero-prefix text, and 0.132 for the fixed template. The first two conditions received negative text judgments for 190/791 and 160/792 outputs, respectively. The template was assigned the corresponding binary class on 195/800 trials.

\begin{table}[!t]
\centering
\caption{Agreement across five folds for Transformer--ResNet-18. Counts are correct predictions by rating class. BA denotes balanced accuracy. Invalid text counts as a failure.}
\label{tab:language-results}
\footnotesize
\setlength{\tabcolsep}{2.5pt}
\begin{tabular}{@{}lrrrr@{}}
\toprule
Output & Non-pos. & Pos. & Total & BA (\%) \\
\midrule
Fixed template & 115/368 & 352/432 & 467/800 & 56.37 \\
Sensor text & 105/368 & 341/432 & 446/800 & 53.73 \\
Zero-prefix text & 73/368 & 340/432 & 413/800 & 49.27 \\
Always positive & 0/368 & 432/432 & 432/800 & 50.00 \\
\bottomrule
\end{tabular}
\end{table}

The fixed verbalization agreed on 467/800 trials (58.38\%). The five-fold logistic model also classified 467 trials correctly, with a different split by class (164 non-positive and 303 positive versus 115 and 352 for the fixed template). The always-positive comparator agreed on 432/800 (54.00\%), 1.75 percentage points below sensor-conditioned text. Sensor-conditioned text agreed on 66 trials missed by the fixed verbalization and missed 87 trials where it agreed. The paired difference was $-2.63$ percentage points (95\% participant-bootstrap interval $-6.25$ to $+1.13$). The fixed-template count uses the trial-level inference export. The checkpoint-selection validation logs contain 468 correct predictions; the separate validation and export passes can sample different temporal indices, and the original sampled indices are unavailable.

\subsection{Motion descriptions and the predicted-label LLM baseline}\label{sec:motion-results}

Across the same 800 trials, 133 sensor-conditioned outputs (16.63\%) and 63 outputs from the predicted-label LLM (7.88\%) explicitly described the robot's movements as rough. Five trials were flagged in both conditions. The trials flagged by the sensor-conditioned text had a mean within-stratum percentile of 49.52 for recorded linear velocity changes, compared with 50.04 for the predicted-label baseline. The difference was $-0.51$ percentile points (95\% participant-bootstrap interval, $-7.05$ to $+8.94$). Relative to the stratum midpoint of 50, the flagged sensor outputs averaged $-0.48$ percentile points (95\% participant-bootstrap interval $-4.01$ to $+3.43$) and the flagged predicted-label outputs averaged $+0.04$ ($-8.36$ to $+5.27$). The angular and speed-normalized measures yielded similarly small differences. Excluding \emph{jarring} reduced the counts from 133 to 11 and from 63 to two, respectively. Most flags in both groups therefore depended on this adjective.

\section{Discussion}\label{sec:discussion}

\subsection{Which recordings to review}

The main comparison concerns the incremental value of robot summaries when a review system already has a trial identifier and a basic property of the robot log, its length. A summary-only comparison against task identity answers a weaker question because task identity ties the repeats. Both the review baseline and the robot-summary model improved the number of less favorably rated trials found at a budget of three recordings over random selection. Their observed yields were close, even though the review baseline had the higher AUROC estimate. The paired intervals encompass either ordering of the models. Adding the summaries to the review baseline gave a LOPO AUROC increment of $+0.002$. The upper endpoint of its conditional interval was $+0.039$ for the original rating grouping and $+0.058$ for the midpoint grouping. These intervals characterize the fitted models under the two rating definitions. Centering the inputs within participant and task allowed gains up to about 0.066 within its conditional interval. The three-trial yield remained the same at the point estimates. These analyses do not establish equivalence.

At the three-trial budget, 60.4\% of recordings selected by the review baseline had less favorable ratings, an increase of 14.4 percentage points over random selection (95\% interval 9.8 to 19.2). The robot-summary model selected 59.2\%. Across the five budgets, adding the summaries changed the review baseline yield by at most 0.063 trials per group in absolute terms. Those budget-specific point estimates describe how the rankings would use limited review time. Pooled accuracy at a fixed threshold describes a separate decision. For example, relative to task identity, the original five-fold robot-summary model correctly flagged 49 more less favorably rated trials and also flagged 44 more favorably rated trials. Rating prevalence varied across both tasks and participants, so accuracy alone does not show that workload.

\subsection{What recorded length represents}

Longer records tended to accompany less favorable ratings. The association between cumulative path length and recorded frame count was moderate, and the decline in ranking after linear adjustment for frame count indicates substantial overlap with length-related variation in the summaries. In bilateral teleoperation, recorded length can reflect operator pace, participant pauses, contact duration, or alignment and recording procedures. Wrist wrench is a property of the coupled physical interaction, and robot velocity reflects both the commanded motion and how the encounter unfolded. The observed associations cannot identify which component led to any rating. Larger identifiers tended to accompany more favorable ratings, but the archive cannot establish whether this reflects execution order, habituation, or another property of the collection and retention procedure.

Fixed-length temporal representations merit a separate check. The four-bin input and the fixed-size Stage~0 loader supplied no explicit frame count. Adding count improved the four-bin robot model from 0.523 to 0.562 within-group AUROC. Task and frame count alone reached 0.688 under the same penalty, so supplying count did not close the gap. The 156 channel features and their joint regularization may also contribute. Their individual effects and the effect of adding count to the neural models remain untested.

\subsection{What a generated report can substantiate}

Trial selection and report validation are two steps in a review workflow. Selection allocates inspection time to recordings. A generated sentence can then express an appraisal or make a claim about those recordings. The fixed classifier verbalization matched the participant-derived labels more often than the sensor-conditioned text, although the paired interval included a small improvement for sensor conditioning. The rough-motion check addressed a distinct question. It found that flagged sensor-conditioned sentences, largely driven by the word \emph{jarring}, corresponded to trials with mean measured linear velocity changes near the within-stratum midpoint. Excluding that word left just 11 sensor-conditioned and two predicted-label flags, so this audit mainly characterizes usage of that term. The training targets were generated from the task and rating-derived label alone. They provided no sensor-verified motion descriptions, which limits what this pipeline can establish about physical grounding. The collected overall ratings and synthetic text targets do not identify individual participants' reasons for their ratings.

\subsection{Limitations}

The review baseline used completed recordings from 20 participants, four teleoperated tasks and one apparatus. The sample included 16 men and four women aged 24--40. This imbalance limits generalization, particularly for models that use visual information. The complete frame count is available only after the encounter. The ranking comparisons evaluate the selected nine summaries under fixed $L_2$ logistic fits. These predictive comparisons do not establish whether force, torque or motion causally affects participant ratings. They do not establish incremental value for other representations, RGB-D or pose under the same reference, nonlinear learners, or transfer to new tasks and autonomous systems. The models were fitted to pooled training participants and assessed on within-participant ranking. The sensitivity check centered predictors within a completed group, while the fitting objective remained pooled classification. Models that optimize ranking directly within groups were not evaluated. The fixed-score bootstrap intervals describe participant variation under these fitted scores and do not include model-refitting variability. The review yield measures recovery of less favorably rated trials and does not measure whether a reviewer could diagnose their cause. The primary label boundary follows the retained grouping, and the midpoint analysis tests sensitivity to that choice. The records available for reanalysis do not establish the number of operators, the task order or its randomization, or the total number of excluded and repeated attempts. The design cannot separate operator-related variation from participant-related variation.

The original neural and language predictions reuse validation partitions for checkpoint selection, and the original time-series normalization includes validation data. The language comparisons pair outputs on the same trials and share fitted model components, with one continuation per condition. Zeroing a learned prefix changes the decoder input, and the text judge has not been cross-checked against human annotation. The post hoc wording check covers a specific lexicon and velocity measure at 3~Hz. Brief contact and release transients can occur between samples. These design choices bound what the results establish about new participants and physical grounding.

\section{Conclusion}\label{sec:conclusion}

Across four teleoperated tasks, a logistic baseline using task, identifier and recorded length outperformed random selection in identifying less favorably rated trials. The nine tested motion and wrench summaries also improved selection over random when added to task identity. Adding those summaries to the review baseline had a small observed effect on within-group ranking and an uncertain effect on three-trial yield. Their ranking performance fell after linear adjustment for recorded length, indicating overlap between the signals in these summaries and the frame count. For review systems that also generate trial reports, the rating agreement of an appraisal and the physical accuracy of its wording require separate validation.

\bibliographystyle{IEEEtran}
\bibliography{references}
\end{document}